\documentclass[letterpaper]{article} 
\usepackage[preprint]{aaai2027}
\usepackage[hyphens]{url}  
\usepackage{graphicx} 
\usepackage{natbib}  
\usepackage{caption} 
\usepackage{algorithm}
\usepackage{algorithmic}
\usepackage{newfloat}
\usepackage{listings}
\DeclareCaptionStyle{ruled}{labelfont=normalfont,labelsep=colon,strut=off} 
\floatstyle{ruled}
\newfloat{listing}{tb}{lst}{}
\floatname{listing}{Listing}
\usepackage{booktabs}
\usepackage{amsmath}
\usepackage{amssymb}
\usepackage{multirow}
\usepackage{array}
\title{Dual-View Temporal-Spectral-Spatial Coupling with Logit-Level Fusion for MI-EEG Decoding}
\author{
    Yuxuan Yao\textsuperscript{\rm 1},
    Li Chen\textsuperscript{\rm 1},
    Houli Zhang\textsuperscript{\rm 2},
    Hongbo Wang\textsuperscript{\rm 1},
    Shijie Guo\textsuperscript{\rm 1},
    Jingjing Luo\textsuperscript{\rm 2}\corresponding
}
\affiliations{
    \textsuperscript{\rm 1}College of Intelligent Robotics and Advanced Manufacturing, Fudan University, Shanghai 200433, People’s Republic of China\\
    \textsuperscript{\rm 2}School of Electronic Information, Central South University, Changsha 410083, Hunan Province, People's Republic of China\\
    \{yaoyx24, chen\_l21\}@m.fudan.edu.cn,
    \{253611038, luojingjing\}@csu.edu.cn,
    \{wanghongbo, guoshijie\}@fudan.edu.cn
}

\begin{document}

\maketitle

\begin{abstract}
Modern EEG decoders increasingly exploit complementary temporal, spectral, and spatial representations of neural activity, particularly in motor imagery (MI) EEG studies. Yet existing multi-view approaches typically integrate these representations without explicitly accounting for heterogeneity across views and how it affects fusion. We propose DVClf, a dual-view coupling and logit-level fusion framework, designed to preserve complementary temporal-spectral-spatial (TSS) evidence and integrate heterogeneous predictions. A time-dominant TSS branch and a frequency-dominant TSS branch model these complementary representations from view-specific perspectives. We systematically study where to fuse evidence from these heterogeneous views and adopt auxiliary-supervised logit-level fusion (ASLF) to integrate the branch outputs after each branch has formed class-discriminative evidence, avoiding unnecessary hidden-space alignment while retaining branch specialization. A reliability-gated mutual learning strategy further enables cross-branch supervision only when trial-level confidence indicates a trustworthy teacher, limiting unreliable knowledge transfer. DVClf achieves state-of-the-art average accuracies of 89.97\%, 90.06\%, 98.25\%, and 80.86\% on BCI Competition IV-2a, IV-2b, HGD, and OpenBMI, respectively. Ablations show that in-branch spatial modeling is essential and that logit-level fusion outperforms feature- and attention-level alternatives. Representation diagnostics reveal that prediction disagreement correlates with the performance gain of logit-level fusion over feature fusion on the large-scale OpenBMI cohort. These results underscore the role of dual-view TSS coupling and logit-level fusion in advancing MI-EEG decoding.
\end{abstract}

\section{Introduction}

Motor imagery brain-computer interfaces (MI-BCIs) decode imagined movement intentions from electroencephalography (EEG) for non-invasive neurorehabilitation, assistive control, and human-computer interaction \cite{pfurtscheller2001motor}. Motor imagery EEG (MI-EEG) decoding can be viewed as an inverse problem: recovering a stable, low-dimensional, task-related latent neural manifold from mixed, non-stationary, subject-specific scalp recordings \cite{lotte2018review,saha2020variability}. With limited training samples, reliable recovery depends more on matching the model structure to the manifold than on network capacity.

During motor imagery, event-related desynchronization and synchronization in the $\mu$ and $\beta$ rhythms \cite{pfurtscheller1999erd} have characteristic cortical distributions and temporal dynamics \cite{ramoser2000csp,wang2004tfsp}. Reliable manifold recovery therefore requires coupled temporal-spectral-spatial (TSS) evidence.

Early convolutional and filter-bank networks replaced hand-crafted features with end-to-end temporal and spatial filtering and rhythm-specific learning to extract local MI patterns from limited trials \cite{schirrmeister2017deep,lawhern2018eegnet,mane2021fbcnet,liu2023fbmsnet,ke2024factnet}. Later variants model non-stationary rhythms across temporal or frequency scales \cite{song2026eegfilternet,bdaqli2026featurefusion}. Transformer, attention, and graph methods capture long-range dependencies, global context, and cross-channel interactions beyond local convolutions \cite{song2023eegconformer,altaheri2023atcnet,zhao2024ctnet,liu2024msvtnet,altaheri2025tcformer,shao2026dgasn}. Multi-branch or multi-domain models use separate pathways for complementary TSS evidence to reduce reliance on one stream and improve robustness across subjects and sessions \cite{wang2024eegfmcnn,wang2024msfnet,li2025dualtsst,huang2025amftcnet,qin2026mscanet,zhao2026mcfanet,qiu2026msarfnet}.

Organizing and fusing task-related TSS evidence remains challenging. Single-stream convolutional and convolutional-Transformer models learn local and global representations in one pathway, where dominant patterns can weaken complementary evidence. Many multi-branch models alleviate this problem with separate domain extractors, then fuse features by concatenation, weighting, reconstruction, or addition \cite{dong2023dualbranch,wang2024eegfmcnn,liu2023odcmbf,zhi2023multidomain,qiu2026msarfnet}, or use attention to estimate cross-branch correspondences for fusion \cite{liang2024eisatc,ma2024attention,zhou2024dualbranch,tao2024adfcnn,qin2026mscanet,zhao2026mcfanet}. Both strategies assume comparable, alignable hidden representations. Low signal-to-noise ratios, non-stationarity, and strong subject and session variability in MI-EEG \cite{lotte2018review,saha2020variability} make aligning heterogeneous branches in hidden space prone to representation mismatch and mutual interference.

We propose a dual-view coupling and logit-level fusion (DVClf) framework for MI-EEG decoding. DVClf organizes complementary TSS evidence into two views that each preserve TSS coupling. The time-dominant branch uses multi-scale temporal convolution kernels to capture temporal dynamics, while the frequency-dominant branch uses learnable Morlet filters to capture $\mu$- or $\beta$-related sub-band structure. To fuse heterogeneous predictions, ASLF combines branch-specific class evidence at the logit level, with CE on the fused output and auxiliary supervision on each branch. Because branch reliability varies across subjects and trials, we gate branch mutual learning via thresholded multimodal negative learning (MNL)~\cite{gong2025mnl}. The gate enables cross-branch supervision only when trial-level confidence indicates a reliable teacher, limiting unreliable knowledge transfer.

Our contributions are:
\begin{itemize}
    \item We systematically study where to fuse heterogeneous EEG evidence by comparing feature-, attention-, and logit-level fusion with the backbone held fixed. The observed hidden-space mismatch motivates ASLF, which combines branch evidence in class space without aligning intermediate representations.
    \item We jointly optimize time- and frequency-dominant branches to model heterogeneous, complementary TSS evidence while preserving TSS coupling within each view.
    \item We analyze trial-level branch preference and use thresholded MNL to gate mutual learning, enabling reliable cross-branch guidance and falling back to ASLF under conflict.
\end{itemize}

\section{Methodology}

\subsection{Overview}

\begin{figure*}[t]
\centering
\includegraphics[width=\textwidth]{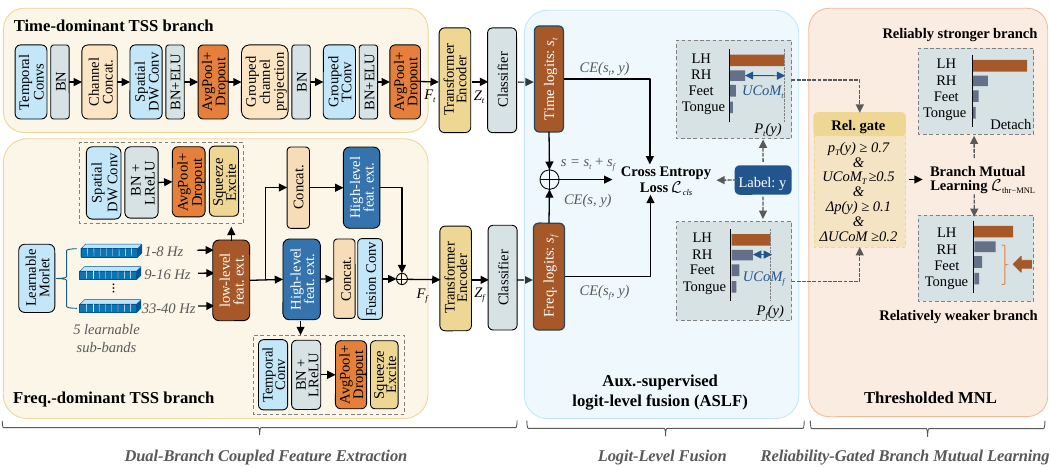}
\caption{Overview of the proposed dual-branch MI-EEG decoding framework. The pipeline contains three stages: dual-branch coupled feature extraction with independent Transformer encoders producing $\mathbf{s}_t$ and $\mathbf{s}_f$; ASLF via $\mathbf{s}=\mathbf{s}_t+\mathbf{s}_f$ with three-term CE; and reliability-gated branch mutual learning, where thresholded MNL activates cross-branch guidance only when the teacher branch passes the reliability gate.}
\label{fig:overview}
\end{figure*}

Given an MI-EEG trial $\mathbf{X}\in\mathbb{R}^{C\times T}$, we build a dual-branch coupled representation framework as the first modeling constraint for manifold recovery. The time-dominant TSS branch models local temporal dynamics and channel-wise spatial layout, while the frequency-dominant TSS branch models MI-related sub-band structure, spatial responses, and cross-band relationships. Neither branch is a pure-temporal or pure-frequency extractor; each preserves TSS coupling within its dominant dimension. Figure~\ref{fig:overview} outlines three stages: coupled feature extraction, ASLF, and reliability-gated branch mutual learning.

\subsection{Time-Dominant TSS Branch}

In the time-dominant TSS branch, parallel temporal convolutions with receptive fields $k_m\in\{16,32,64\}$ capture local dynamics at multiple scales. The features are concatenated along the channel dimension and passed through in-branch depth-wise spatial convolution ($\mathrm{DWConv}_{C\times1}$) to jointly model waveform evolution and spatial distributions across EEG channels. Average pooling, dropout, point-wise convolution, and TCFormer-inspired grouped temporal convolution~\cite{altaheri2025tcformer} provide downsampling, regularization, channel compression, and high-level temporal refinement, respectively, yielding $\mathbf{F}_{t}$ for Transformer refinement and branch-specific logit prediction.

\subsection{Frequency-Dominant TSS Branch}

This branch models sub-band rhythms with spatial modeling in each spectral path. The learnable continuous wavelet-based multi-branch attentive convolutional neural network~\cite{kim2024learnablewavelet} inspires its design through adaptive wavelet convolutions with local sub-band and global cross-band paths. EEG is first projected into $B$ learnable Morlet sub-bands. The kernel for sub-band $b$ is
\begin{equation}
\psi_{a_b}(t)
=
\frac{1}{\sqrt{a_b}}
\psi
\left(
\frac{t}{a_b}
\right),
\quad
\mathbf{H}_{b,c}
=
\mathbf{X}_{c}
*
\psi_{a_b},
\end{equation}
where $\mathbf{X}_{c}$ is EEG channel $c$ and $*$ denotes 1D convolution. Wavelet convolution weights and scales $\{a_b\}_{b=1}^{B}$ are learnable. Each $a_b$ controls the center frequency, adapting the spectral window to MI rhythms. We use $B=5$ sub-bands across the main MI range below $40$~Hz, each with $8$ learnable wavelet filters. The same in-branch spatial modeling as in the temporal branch yields $\mathbf{S}_{b}$ for each sub-band. Squeeze-and-excitation (SE) recalibration~\cite{hu2018senet} then produces $\tilde{\mathbf{S}}_{b}$.

The \emph{local} spectral-spatial path processes each $\tilde{\mathbf{S}}_{b}$ independently to obtain $\mathbf{F}_{f,b}^{l}$, then concatenates and fuses the features by point-wise convolution into $\mathbf{F}_{f}^{l}$. The \emph{global} path concatenates intermediate sub-band representations and applies cross-band fusion convolution to obtain $\mathbf{F}_{f}^{g}$. Their sum $\mathbf{F}_{f}$ captures $\mu$- or $\beta$-related sub-band rhythm responses and complementary cross-band relationships with their spatial distributions.

\subsection{Transformer Feature Refinement}

Convolutions mainly capture local temporal and time-frequency patterns and spatial distributions. To model global sequence dependencies while keeping the model compact, separate single-layer Transformers of the same lightweight design refine $\mathbf{F}_{t}$ and $\mathbf{F}_{f}$ into $\mathbf{Z}_{t}$ and $\mathbf{Z}_{f}$. Branch-specific heads output logits $\mathbf{s}_t$ and $\mathbf{s}_f$ (Figure~\ref{fig:overview}, left). Each encoder uses multi-head self-attention~\cite{vaswani2017attention}.

\subsection{Logit-level Fusion}

In the dual-branch framework, the central fusion question is where heterogeneous $\mathbf{z}_t$ and $\mathbf{z}_f$ should be combined and under what assumptions. Feature-level fusion, such as feature addition, can be written as
\begin{equation}
\mathbf{h}=\mathbf{z}_t+\mathbf{z}_f,\quad
\mathbf{s}=\mathbf{W}\mathbf{h}=\mathbf{W}\mathbf{z}_t+\mathbf{W}\mathbf{z}_f .
\label{eq:feat_add}
\end{equation}
This formulation implicitly assumes that $\mathbf{z}_t$ and $\mathbf{z}_f$ already lie in an alignable hidden space and share the same classification mapping $\mathbf{W}$. For MI-EEG, temporal dynamics and spectral rhythms are more appropriately viewed as projections of a shared latent neural factor $\mathbf{u}$:
\begin{equation}
\mathbf{z}_t=\mathbf{A}_t\mathbf{u}+\boldsymbol{\epsilon}_t,\quad
\mathbf{z}_f=\mathbf{A}_f\mathbf{u}+\boldsymbol{\epsilon}_f,
\label{eq:latent_proj}
\end{equation}
where $\mathbf{A}_t$ and $\mathbf{A}_f$ denote the projection matrices of the temporal and frequency branches. When $\mathbf{A}_t \neq \mathbf{A}_f$, $\mathbf{z}_t$ and $\mathbf{z}_f$ are not necessarily dimension-wise aligned, and direct feature addition may cause discriminative cancellation or noise propagation. Concatenation followed by a linear layer yields $\mathbf{W}_{\mathrm{cat}}[\mathbf{z}_t;\mathbf{z}_f]=\mathbf{W}_t\mathbf{z}_t+\mathbf{W}_f\mathbf{z}_f$, relaxing the requirement for dimension-wise alignment through branch-specific projections.

For heterogeneous MI-EEG branches, low signal-to-noise ratios, non-stationarity, and subject variability can make both strong alignment assumptions difficult to satisfy: additive feature fusion requires hidden-space alignment, and attention fusion requires stable correspondence between temporal and frequency tokens.

Logit-level fusion combines class evidence from the two branches in a shared class space. Let $\mathbf{s}_t=g_t(\mathbf{z}_t)$ and $\mathbf{s}_f=g_f(\mathbf{z}_f)$ be the branch logits. ASLF fuses them by addition:
\begin{equation}
\mathbf{s}=\mathbf{s}_t+\mathbf{s}_f.
\label{eq:logit_fusion}
\end{equation}
Let $p_b(c\mid\mathbf{z}_b)=\mathrm{softmax}(\mathbf{s}_b)_c$ for $b\in\{t,f\}$. If the branch representations are approximately conditionally independent given the class label, the joint posterior admits a product-of-experts (PoE) approximation~\cite{hinton2002poe}:
\begin{equation}
p(y=c\mid\mathbf{z}_t,\mathbf{z}_f)
\propto
\frac{p_t(c\mid\mathbf{z}_t)\,p_f(c\mid\mathbf{z}_f)}{p(c)}.
\label{eq:poe_posterior}
\end{equation}
Taking logs gives $s_{t,c}+s_{f,c}-\log p(c)$ up to a class-independent additive constant. Logit addition therefore approximates the PoE fusion rule when the class prior is approximately uniform or its correction is absorbed into the classifier bias.

We tested Pearson's $r$ between the branches' binary trial-level error indicators by shuffling one branch's indicators within each subject--true-class group and recomputing $r$ after each of 5,000 shuffles. Correlations were nonsignificant on BCIC-IV-2a ($r=-0.006$, $p=0.77$) and BCIC-IV-2b ($r=0.028$, $p=0.18$). These error-level results are consistent with the conditional-independence approximation.

To preserve each branch's discriminative ability, ASLF applies cross-entropy (CE) to the fused output and auxiliary CE to both branch outputs:
\begin{equation}
\mathcal{L}_{\mathrm{cls}}
=
\mathrm{CE}(\mathbf{s},y)
+
\mathrm{CE}(\mathbf{s}_t,y)
+
\mathrm{CE}(\mathbf{s}_f,y).
\label{eq:l_cls}
\end{equation}

\subsection{Hidden-Space Fusion Diagnostics}

Let $\mathbf{X},\mathbf{Y}\in\mathbb{R}^{N\times d}$ contain pooled trial-level features from the time- and frequency-dominant branches, respectively. Rows are matched by trial, and each feature column is mean-centered to obtain $\tilde{\mathbf{X}}$ and $\tilde{\mathbf{Y}}$. We measure feature similarity using linear CKA~\cite{kornblith2019cka}:
\begin{equation}
\mathrm{CKA}(\mathbf{X},\mathbf{Y})=
\frac{\|\tilde{\mathbf{X}}^{\top}\tilde{\mathbf{Y}}\|_F^2}
{\|\tilde{\mathbf{X}}^{\top}\tilde{\mathbf{X}}\|_F
 \|\tilde{\mathbf{Y}}^{\top}\tilde{\mathbf{Y}}\|_F}.
\label{eq:linear_cka}
\end{equation}
For orthogonal Procrustes alignment~\cite{schonemann1966procrustes}, we obtain the optimal orthogonal transform $\mathbf R^*=\mathbf U\mathbf V^\top$ from the SVD $\tilde{\mathbf X}^{\top}\tilde{\mathbf Y}=\mathbf U\boldsymbol\Sigma\mathbf V^\top$ and compute the normalized residual:
\begin{equation}
\mathrm{Proc}(\mathbf{X},\mathbf{Y})=
\frac{\|\tilde{\mathbf{X}}\mathbf R^*-\tilde{\mathbf{Y}}\|_F}
{\|\tilde{\mathbf{Y}}\|_F}.
\label{eq:procrustes_residual}
\end{equation}
Higher CKA indicates greater feature similarity, while a larger residual indicates greater mismatch after alignment.

For each cross-attention row $\mathbf a=(a_1,\ldots,a_L)$ over $L$ keys, we compute normalized entropy and the maximum attention weight. We average both metrics over queries, heads, and trials:
\begin{equation}
\begin{aligned}
H_{\mathrm{norm}}(\mathbf a)
&=-\frac{\sum_{j=1}^{L}a_j\log a_j}{\log L},\\
\mathrm{MaxAttn}
&=\mathbb E\!\left[\max_{1\le j\le L}a_j\right].
\end{aligned}
\label{eq:attention_metrics}
\end{equation}
Entropy near $1$ indicates nearly uniform attention. A larger $\mathrm{MaxAttn}$ means more weight is assigned to the most attended key.

While the above representation diagnostics characterize hidden-space mismatch, the two branches may still agree on class predictions. To examine whether subjects with greater branch disagreement benefit more from logit-level fusion over feature-level fusion, we define the disagreement rate for subject $i$ as
\begin{equation}
D_i = \frac{1}{|\mathcal{T}_i|}\sum_{j\in\mathcal{T}_i}
\mathbb{I}\!\left[\arg\max_c s_{t,c}^{(j)} \neq \arg\max_c s_{f,c}^{(j)}\right],
\label{eq:branch_disagreement}
\end{equation}
where $\mathcal{T}_i$ denotes the test trials of subject $i$, and $s_{t,c}^{(j)}$ and $s_{f,c}^{(j)}$ are the two branches' logits for class $c$ on trial $j$.

\subsection{Reliability-Gated Branch Mutual Learning}

Although the ASLF loss avoids forced hidden-space alignment, it does not specify how evidence from the two branches should be used on each trial. We first estimate branch reliability and form trial-level teacher--student relations: the more reliable branch guides the less reliable branch, while unreliable or conflicting cases are handled by the ASLF objective. For branch $b\in\{t,f\}$, reliability is measured by the ground-truth confidence and the unimodal confidence margin (UCoM)~\cite{gong2025mnl}:
\begin{equation}
p_y^b=\mathrm{Softmax}(\mathbf{s}_b)_y,\quad
\mathrm{UCoM}^b=s_{b,y}-\max_{c\neq y}s_{b,c}.
\label{eq:py_ucom}
\end{equation}
Here, $p_y^b$ measures confidence on the ground-truth class, and $\mathrm{UCoM}^b$ measures the logit margin over the strongest competing class.

Following MNL~\cite{gong2025mnl}, we match teacher probabilities only on non-target classes and retain CE supervision for the target class. Taking $t\!\rightarrow\! f$ as an example,
\begin{equation}
\mathcal{L}_{t\rightarrow f}
=
-\sum_{c\neq y} \tilde{p}_{t,c}\log p_{f,c},
\label{eq:l_t_f}
\end{equation}
where $\tilde p_{t,c}=\mathrm{stopgrad}(p_{t,c})$. The reverse direction is symmetric.

Let $\mathbf r^{t/f}=(p_y^t,\mathrm{UCoM}^t,p_y^t-p_y^f,\mathrm{UCoM}^t-\mathrm{UCoM}^f)^\top$ and swap $t$ and $f$ for $\mathbf r^{f/t}$. Guidance requires meeting all four thresholds $\boldsymbol\theta=(0.70,0.50,0.10,0.20)^\top$.
\begin{equation}
\mathbb{I}_{t\rightarrow f}=\mathbb{I}\big[\mathbf{r}^{t/f}\succeq\boldsymbol{\theta}\big],\quad
\mathbb{I}_{f\rightarrow t}=\mathbb{I}\big[\mathbf{r}^{f/t}\succeq\boldsymbol{\theta}\big].
\label{eq:threshold_indicator}
\end{equation}
The gated MNL loss and final training objective are
\begin{align}
\mathcal{L}_{\text{thr-MNL}}
&=
\frac{
\mathbb{I}_{t\rightarrow f}\mathcal{L}_{t\rightarrow f}
+
\mathbb{I}_{f\rightarrow t}\mathcal{L}_{f\rightarrow t}
}{
\mathbb{I}_{t\rightarrow f}+\mathbb{I}_{f\rightarrow t}+\epsilon
},
\label{eq:thr_mnl}\\
\mathcal{L}&=\mathcal{L}_{\mathrm{cls}}+\lambda_{\mathrm{MNL}}\mathcal{L}_{\text{thr-MNL}}.
\label{eq:total_loss}
\end{align}
From epoch 200 onward, $\mathcal{L}_{\text{thr-MNL}}$ is applied only when branch evidence gives a reliable teacher--student direction; otherwise training falls back to the ASLF loss.

\section{Experiments}

\subsection{Experimental Setup}

\textbf{Datasets.}
We conduct experiments on four public MI-EEG datasets: BCI Competition IV-2a (BCIC-IV-2a)~\cite{tangermann2012review}, BCI Competition IV-2b (BCIC-IV-2b)~\cite{tangermann2012review}, the High-Gamma Dataset (HGD)~\cite{schirrmeister2017deep}, and OpenBMI~\cite{lee2019openbmi}. Table~\ref{tab:dataset_setup} summarizes the dataset and preprocessing settings. All experiments follow a within-subject cross-session classification protocol, and classification accuracy is used as the evaluation metric. Given the limited trials per subject (e.g., 288 on BCIC-IV-2a), we used all training trials without a separate validation split.

\begin{table*}[!t]
\centering
\small
\begin{tabular*}{\textwidth}{@{\extracolsep{\fill}}lccclll@{}}
\toprule
Dataset & Subjects & EEG Channels & Classes & Filter & Window (s) & Split \\
\midrule
BCIC-IV-2a & 9 & 22 & 4 & 0--40 Hz & [0, 4.0] & train/test sessions \\
BCIC-IV-2b & 9 & 3 & 2 & none & [0, 4.5] & sessions 0--2 / 3--4 \\
HGD & 14 & 128 total, 44 used & 4$^{+}$ & 4 Hz high-pass & [-0.5, 4.0] & train/test runs \\
OpenBMI & 54 & 62 total, 20 used & 2 & 4--40 Hz & [0, 4.0] & session 1 / session 2 \\
\bottomrule
\end{tabular*}
\caption{Dataset and preprocessing settings. \emph{Task:} 2 = LH/RH; 4 = LH/RH/feet/tongue; 4$^{+}$ = LH/RH/feet/rest. All datasets are resampled to $250$~Hz. For HGD, artifact trials whose absolute peak amplitude is $\geq 800~\mu\mathrm{V}$ are removed.}
\label{tab:dataset_setup}
\end{table*}
\noindent\textbf{Compared Methods.}
We compare multiple methods, including multi-branch MI-EEG decoders.
A. Shared baselines.
(1)~ConvNet~\cite{schirrmeister2017deep}.
(2)~EEGNet~\cite{lawhern2018eegnet}.
(3)~Conformer~\cite{song2023eegconformer}.
(4)~ATCNet~\cite{altaheri2023atcnet}.
(5)~MSFNet~\cite{wang2024msfnet}.
(6)~Dual-TSST~\cite{li2025dualtsst}.
(7)~AMFTCNet~\cite{huang2025amftcnet}.
To assess how well general-purpose time-series models capture MI-EEG patterns, we also train TSLANet~\cite{eldele2024tslanet} on the same splits.
B. Dataset-specific baselines.
On BCIC-IV-2a we further include (1)~TCFormer~\cite{altaheri2025tcformer} and (2)~FACT-Net~\cite{ke2024factnet}.
On BCIC-IV-2b we further include (1)~TSFCNet~\cite{zhi2023multidomain}.
On HGD we further include (1)~TCNet\_Fusion~\cite{musallam2021tcnetfusion}.
On OpenBMI we further include (1)~FBCNet~\cite{mane2021fbcnet}, (2)~CTNet~\cite{zhao2024ctnet}, (3)~EEG-TCNet~\cite{ingolfsson2020eegtcnet}, and (4)~ADFCNN~\cite{tao2024adfcnn}.
\par\noindent\textbf{Implementation Details.}
Training uses Adam~\cite{kingma2015adam} with an initial learning rate of 0.0009, weight decay of 0.01, batch size 48, for 1000 epochs. We use a warmup cosine schedule with 20 warmup epochs and label smoothing~\cite{szegedy2016inception} of 0.2. For data augmentation, Segment and Recombine (SAR)~\cite{lotte2015calibration,song2023eegconformer} splits same-class trials into $K$ temporal segments and recombines them into same-label pseudo trials. We use $K=9$ for $T=1125$, $K=8$ for $T$ divisible by 8, and $K=7$ otherwise. Gated MNL starts at epoch 200 with $\lambda_{\mathrm{MNL}}=1.0$.

\subsection{Dual-Branch Framework Performance on Benchmarks}

\begin{table*}[!t]
\centering
\small
\setlength{\tabcolsep}{1.8pt}
\begin{tabular*}{\textwidth}{@{\extracolsep{\fill}}l*{10}{c}@{}}
\toprule
Method & A01 & A02 & A03 & A04 & A05 & A06 & A07 & A08 & A09 & Avg. $\pm$ Std. \\
\midrule
ConvNet & 76.39 & 55.21 & 89.24 & 74.65 & 56.94 & 54.17 & 92.71 & 77.08 & 76.39 & 72.53 $\pm$ 13.42 \\
EEGNet & 85.76 & 61.46 & 88.54 & 67.01 & 55.90 & 52.08 & 89.58 & 83.33 & 86.87 & 74.50 $\pm$ 14.36 \\
Conformer & 88.19 & 61.46 & 93.40 & 78.13 & 52.08 & 65.28 & 92.36 & 88.19 & 88.89 & 78.66 $\pm$ 14.43 \\
ATCNet & 90.27 & 71.18 & 96.52 & 85.76 & 82.63 & 77.08 & 95.83 & 85.76 & 90.62 & 86.18 $\pm$ 8.35 \\
TCFormer & 90.97 & \textbf{76.04} & 96.52 & 87.84 & 78.81 & 74.65 & 96.52 & 88.88 & 90.97 & 86.80 $\pm$ 8.34 \\
FACT-Net & 86.46 & 67.36 & 93.06 & 73.26 & 78.82 & 70.83 & 88.54 & 86.11 & 81.60 & 80.67 $\pm$ 8.24 \\
MSFNet & 83.68 & 74.15 & 90.68 & 76.90 & 78.83 & 68.04 & 88.30 & 79.52 & 84.16 & 80.47 $\pm$ 6.67 \\
Dual-TSST & 90.53 & 65.28 & 94.79 & 78.47 & 77.08 & 67.01 & 94.44 & 90.97 & 86.46 & 82.78 $\pm$ 10.68 \\
TSLANet & 82.99 & 57.99 & 93.40 & 73.96 & 76.74 & 66.67 & 89.58 & 88.89 & 85.76 & 79.55 $\pm$ 11.06 \\
Ours & \textbf{94.10} & 74.31 & \textbf{97.57} & \textbf{91.32} & \textbf{86.81} & \textbf{78.82} & \textbf{99.31} & \textbf{94.44} & \textbf{93.06} & \textbf{89.97 $\pm$ 7.98} \\
\bottomrule
\end{tabular*}
\caption{Best epoch accuracy (\%) on BCIC-IV-2a.}
\label{tab:bcic2a_results}
\end{table*}

\begin{table*}[!t]
\centering
\small
\setlength{\tabcolsep}{1.8pt}
\begin{tabular*}{\textwidth}{@{\extracolsep{\fill}}l*{10}{c}@{}}
\toprule
Method & B01 & B02 & B03 & B04 & B05 & B06 & B07 & B08 & B09 & Avg. $\pm$ Std. \\
\midrule
ConvNet & 76.56 & 50.00 & 51.56 & 96.88 & 93.13 & 85.31 & 83.75 & 91.56 & 85.62 & 79.37 $\pm$ 16.27 \\
EEGNet & 75.94 & 57.64 & 58.43 & 98.13 & 81.25 & 88.75 & 84.06 & 93.44 & 89.69 & 80.81 $\pm$ 13.64 \\
Conformer & 82.50 & 65.71 & 63.75 & 98.44 & 86.56 & 90.31 & 87.81 & 94.38 & 92.19 & 84.63 $\pm$ 11.49 \\
ATCNet & 75.31 & 65.00 & \textbf{87.19} & 98.44 & 93.44 & 84.38 & 85.00 & 92.19 & 91.25 & 85.80 $\pm$ 9.64 \\
TSFCNet & 76.25 & 70.00 & 83.75 & 97.50 & 72.81 & 86.56 & 88.44 & 92.50 & 89.69 & 84.17 $\pm$ 8.78 \\
AMFTCNet & 79.37 & 69.64 & 83.75 & \textbf{99.06} & 97.50 & 89.69 & 89.38 & 93.75 & 92.19 & 88.26 $\pm$ 8.80 \\
Dual-TSST & 84.68 & 67.82 & 84.06 & 98.13 & 99.37 & 91.56 & \textbf{92.50} & 93.44 & \textbf{92.81} & 89.37 $\pm$ 9.03 \\
TSLANet & 78.44 & 71.43 & 86.25 & 97.19 & 92.50 & 87.19 & 90.94 & 91.88 & 88.12 & 87.10 $\pm$ 7.39 \\
Ours & \textbf{85.00} & \textbf{71.78} & 86.25 & 98.12 & \textbf{99.68} & \textbf{92.18} & \textbf{92.50} & \textbf{95.31} & 89.68 & \textbf{90.06 $\pm$ 7.96} \\
\bottomrule
\end{tabular*}
\caption{Best epoch accuracy (\%) on BCIC-IV-2b.}
\label{tab:bcic2b_results}
\end{table*}

\begin{table*}[t]
\centering
\small
\setlength{\tabcolsep}{1.2pt}
\begin{tabular*}{\textwidth}{@{\extracolsep{\fill}}lccccccccccccccc@{}}
\toprule
Method & S01 & S02 & S03 & S04 & S05 & S06 & S07 & S08 & S09 & S10 & S11 & S12 & S13 & S14 & Avg. $\pm$ Std. \\
\midrule
ConvNet & 90.63 & 90.00 & 96.88 & 96.25 & 91.87 & 89.38 & 88.12 & 94.37 & 96.88 & 88.75 & 75.62 & 94.37 & 91.87 & 90.00 & 91.07 $\pm$ 5.18 \\
EEGNet & 91.87 & 93.13 & 99.38 & 95.00 & 98.12 & 96.25 & 91.82 & 93.13 & 97.50 & 88.75 & 76.25 & 90.62 & 94.34 & 76.25 & 91.60 $\pm$ 6.89 \\
TCNet\_Fusion & 95.00 & 95.00 & 99.38 & 95.63 & 97.50 & 95.63 & 92.45 & 95.00 & 98.12 & 88.12 & 78.12 & 93.75 & 94.34 & 84.38 & 93.03 $\pm$ 5.58 \\
ATCNet & 96.25 & 93.75 & 99.38 & 96.88 & 95.00 & 98.12 & 94.34 & 94.37 & 97.50 & 90.62 & 80.63 & 97.50 & 94.97 & 84.38 & 93.84 $\pm$ 5.13 \\
MSFNet & 93.00 & 92.00 & 96.88 & 96.25 & 96.88 & 91.87 & 93.13 & 95.63 & 95.00 & 91.38 & 85.13 & 95.25 & 93.75 & \textbf{91.63} & 93.41 $\pm$ 2.97 \\
AMFTCNet & \textbf{97.50} & \textbf{98.12} & \textbf{100.00} & 96.88 & 98.75 & 97.50 & 95.60 & 96.88 & 98.12 & 91.87 & 89.38 & 97.50 & 94.34 & 86.25 & 95.62 $\pm$ 3.76 \\
TSLANet & 93.75 & 86.25 & 98.75 & \textbf{100.00} & 97.50 & 92.50 & 88.05 & 99.38 & 93.75 & 95.62 & 97.50 & 96.25 & 97.48 & 85.62 & 94.46 $\pm$ 4.60 \\
Ours & 96.87 & 96.87 & \textbf{100.00} & \textbf{100.00} & \textbf{100.00} & \textbf{99.37} & \textbf{98.11} & \textbf{100.00} & \textbf{100.00} & \textbf{96.87} & \textbf{99.37} & \textbf{99.37} & \textbf{99.37} & 89.37 & \textbf{98.25 $\pm$ 2.74} \\
\bottomrule
\end{tabular*}
\caption{Best epoch accuracy (\%) on HGD.}
\label{tab:hgd_results}
\end{table*}

\begin{table*}[!t]
\centering
\small
\setlength{\tabcolsep}{2.5pt}
\begin{tabular*}{\textwidth}{@{\extracolsep{\fill}}l*{8}{c}@{}}
\toprule
 & ConvNet & EEGNet & FBCNet & CTNet & EEG-TCNet & ADFCNN & TSLANet & Ours \\
\midrule
Avg. & 68.67 & 70.73 & 74.57 & 64.86 & 72.15 & 72.37 & 74.94 & \textbf{80.86} \\
Std. & 17.28 & 17.46 & 13.96 & 14.81 & 15.33 & 15.79 & 13.46 & \textbf{13.14} \\
\bottomrule
\end{tabular*}
\caption{Best epoch accuracy (\%) on OpenBMI.}
\label{tab:openbmi_results}
\end{table*}

Tables~\ref{tab:bcic2a_results}--\ref{tab:openbmi_results} report our model's within-subject cross-session best epoch accuracy with seed 0. To assess model stability, we also ran experiments with five additional random seeds (standard deviations of \mbox{0.16\%--0.58\%}), and the training curves show that accuracy generally rises, with last-epoch results still exceeding several baselines. The proposed method achieves state-of-the-art averages on all four datasets: $89.97\%\pm7.98\%$ on BCIC-IV-2a, $90.06\%\pm7.96\%$ on BCIC-IV-2b, $98.25\%\pm2.74\%$ on HGD, and $80.86\%\pm13.14\%$ on OpenBMI. As a general-purpose time-series model, TSLANet showed competitive performance in EEG decoding but still trailed the strongest EEG-specific models. Paired Wilcoxon signed-rank and paired $t$-tests yield $p<0.01$ on BCIC-IV-2a and HGD, and $p<0.05$ on BCIC-IV-2b except against Dual-TSST. On OpenBMI, subject-wise testing is unavailable for most baselines; our method is over five points higher in average accuracy with lower standard deviation.

\subsection{Dual Branches Need TSS Coupling}

From the perspective of TSS evidence modeling, temporal, spectral, and spatial information in MI-EEG should form coupled branch representations rather than independent factors. Table~\ref{tab:dual_branch_ablation} first shows that a single TSS branch is insufficient: both the time-dominant TSS branch (T-branch) and frequency-dominant TSS branch (F-branch) underperform the complete T+F model, indicating partial MI-related evidence recovery.

\begin{table}[t]
\centering
\small
\setlength{\tabcolsep}{1.3pt}
\begin{tabular*}{\columnwidth}{@{\extracolsep{\fill}}lccc@{}}
\toprule
Method & BCIC-IV-2a & BCIC-IV-2b & HGD \\
\midrule
\multicolumn{4}{@{}c@{}}{\textit{Single-branch}} \\
\midrule
T & 84.57 $\pm$ 7.68 & 88.91 $\pm$ 8.50 & 96.02 $\pm$ 5.44 \\
F & 81.91 $\pm$ 12.06 & 86.23 $\pm$ 11.21 & 97.14 $\pm$ 3.60 \\
T w/o S & 42.52 $\pm$ 4.30 & 58.45 $\pm$ 4.16 & 58.41 $\pm$ 6.77 \\
F w/o S & 39.81 $\pm$ 6.08 & 60.75 $\pm$ 4.72 & 59.93 $\pm$ 7.09 \\
\midrule
\multicolumn{4}{@{}c@{}}{\textit{Dual-branch}} \\
\midrule
(T+F) w/o S & 45.10 $\pm$ 5.44 & 60.21 $\pm$ 4.71 & 62.25 $\pm$ 8.06 \\
T w/o S + F & 75.35 $\pm$ 10.83 & 82.90 $\pm$ 11.76 & 93.34 $\pm$ 5.40 \\
T + F w/o S & 76.00 $\pm$ 7.78 & 87.96 $\pm$ 8.84 & 93.02 $\pm$ 8.24 \\
T+F & \textbf{89.97 $\pm$ 7.98} & \textbf{90.06 $\pm$ 7.96} & \textbf{98.25 $\pm$ 2.74} \\
\midrule
\multicolumn{4}{@{}c@{}}{\textit{Triple-branch}} \\
\midrule
(T+F) w/o S + S & 54.32 $\pm$ 10.16 & 75.15 $\pm$ 11.10 & 79.85 $\pm$ 8.27 \\
T+F+S & 87.11 $\pm$ 8.75 & 89.90 $\pm$ 8.36 & 97.36 $\pm$ 3.89 \\
\bottomrule
\end{tabular*}
\caption{Single-, dual-, and triple-branch ablation on BCIC-IV-2a, BCIC-IV-2b, and HGD. T and F denote time- and frequency-dominant TSS branches with in-branch spatial modeling, respectively; w/o S removes in-branch spatial modeling from the indicated branch(es), and +S denotes an extra standalone spatial branch.}
\label{tab:dual_branch_ablation}
\end{table}

Each branch should preserve TSS coupling in its dominant temporal or spectral view through in-branch spatial modeling. Removing this modeling from either branch degrades single- and dual-branch performance, with larger drops when both lose it (Table~\ref{tab:dual_branch_ablation}). Thus, the full T+F model owes its advantage to coupling in both branches. T+F+S, with an additional independent spatial branch S, performs worse than T+F, suggesting that S is redundant and cannot replace in-branch spatial coupling.

\subsection{Heterogeneous Branches Favor Logit-level Fusion}

\begin{table}[!t]
\centering
\small
\setlength{\tabcolsep}{1.3pt}
\begin{tabular*}{\columnwidth}{@{\extracolsep{\fill}}lccc@{}}
\toprule
Method & BCIC-IV-2a & BCIC-IV-2b & HGD \\
\midrule
\multicolumn{4}{@{}c@{}}{\textit{Feature-level}} \\
\midrule
Add & 82.75 $\pm$ 11.51 & 85.55 $\pm$ 11.37 & 97.90 $\pm$ 2.96 \\
Concat & 83.06 $\pm$ 12.38 & 85.99 $\pm$ 11.35 & 98.21 $\pm$ 1.99 \\
Weighted & 83.64 $\pm$ 11.37 & 85.69 $\pm$ 11.91 & 98.08 $\pm$ 2.61 \\
Gated & 82.64 $\pm$ 12.07 & 85.94 $\pm$ 11.56 & 98.08 $\pm$ 2.53 \\
Add + aux. CE & 83.06 $\pm$ 12.32 & 86.44 $\pm$ 11.68 & 98.03 $\pm$ 3.15 \\
Concat + aux. CE & 82.75 $\pm$ 12.06 & 87.99 $\pm$ 8.80 & 97.45 $\pm$ 3.52 \\
\midrule
\multicolumn{4}{@{}c@{}}{\textit{Attention-level}} \\
\midrule
Cross-attention & 81.56 $\pm$ 12.09 & 85.65 $\pm$ 12.23 & 98.08 $\pm$ 2.33 \\
\midrule
\multicolumn{4}{@{}c@{}}{\textit{Logit-level}} \\
\midrule
Concat & 88.08 $\pm$ 7.80 & \textbf{90.27 $\pm$ 7.60} & 98.08 $\pm$ 3.12 \\
Weighted & 89.12 $\pm$ 8.01 & 89.60 $\pm$ 7.89 & 98.14 $\pm$ 2.95 \\
Add & 89.27 $\pm$ 8.19 & 89.70 $\pm$ 8.02 & 98.18 $\pm$ 2.88 \\
ASLF & \textbf{89.78 $\pm$ 8.01} & 90.06 $\pm$ 7.96 & \textbf{98.25 $\pm$ 2.74} \\
\bottomrule
\end{tabular*}
\caption{Fusion-level comparison on BCIC-IV-2a, BCIC-IV-2b, and HGD.}
\label{tab:fusion_level_ablation}
\end{table}

With coupled dual-branch representations, where should heterogeneous evidence be fused? Feature fusion assumes alignable hidden features, attention fusion assumes stable cross-branch token correspondences, and logit fusion requires only comparable class evidence. With the backbone fixed, logit fusion consistently outperforms feature and attention fusion on BCIC-IV-2a and BCIC-IV-2b (Table~\ref{tab:fusion_level_ablation}). On BCIC-IV-2a, logit Add leads the best feature fusion by about $5.63$ points. Auxiliary CE for feature fusion does not close the gap, indicating that the fusion space is the main issue. On HGD, higher feature similarity and weaker geometric mismatch make hidden-space fusion less harmful (Table~\ref{tab:representation_diagnosis}), narrowing the gap. Logit fusion gains are largest with greater branch heterogeneity and feature misalignment. In a cross-backbone check on BCIC-IV-2a, TSFCNet logit addition and concatenation both outperform their feature-level counterparts, further supporting fusion of heterogeneous outputs in class space.

\subsection{Representation Diagnostics Reveal Hidden-Space Misalignment}

\begin{table}[t]
\centering
\small
\setlength{\tabcolsep}{4pt}
\begin{tabular*}{\columnwidth}{@{\extracolsep{\fill}}lccc@{}}
\toprule
Metric & BCIC-IV-2a & BCIC-IV-2b & HGD \\
\midrule
$\mathrm{CKA}$ $\downarrow$ & 0.024 & 0.055 & 0.181 \\
$\mathrm{Proc}$ $\uparrow$ & 0.993 & 0.994 & 0.972 \\
\midrule
$H_{\mathrm{norm}}$ $\downarrow$ & 1.000 & 1.000 & 1.000 \\
$\mathrm{MaxAttn}$ $\uparrow$ & 0.0588 & 0.0513 & 0.0500 \\
\bottomrule
\end{tabular*}
\caption{Representation diagnostics on BCIC-IV-2a, BCIC-IV-2b, and HGD.}
\label{tab:representation_diagnosis}
\end{table}

At the representation level, Table~\ref{tab:representation_diagnosis} explains the performance gap through feature similarity and attention. On BCIC-IV-2a and BCIC-IV-2b, $\mathrm{CKA}$ of $0.024$ and $0.055$ and $\mathrm{Proc}$ near one indicate substantial temporal--frequency feature misalignment even after optimal orthogonal alignment, hindering feature fusion. On all three datasets, $H_{\mathrm{norm}}=1.000$ and $\mathrm{MaxAttn}\approx0.05$ suggest near-uniform attention, making it hard for attention fusion to establish stable cross-branch token correspondences. HGD's higher $\mathrm{CKA}$ ($0.181$) and lower $\mathrm{Proc}$ ($0.972$) explain its smaller hidden-space versus logit fusion gap.

\subsection{Subject-Level Analysis Links Branch Disagreement to Fusion Gains}

\begin{figure}[t]
\centering
\includegraphics[width=\columnwidth]{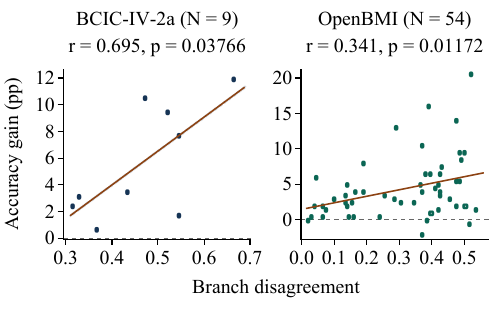}
\caption{Subject-wise branch disagreement and accuracy gain of logit-level fusion over feature-level fusion, in percentage points, on BCIC-IV-2a ($N=9$) and OpenBMI ($N=54$). Each point represents one subject. The lines show linear fits, and the annotations give Pearson's $r$ and the corresponding $p$-value.}
\label{fig:branch_disagreement_gain}
\end{figure}

At the subject level, disagreement helps explain logit fusion's stability under branch conflict. On BCIC-IV-2a ($N=9$), with low $\mathrm{CKA}$ ($0.024$) and high $\mathrm{Proc}$ ($0.993$), greater disagreement correlates with a larger gain of logit Add over feature fusion (Pearson $r=0.695$, $p=0.038$). With conflicting class evidence, hard mixing of unaligned features is more likely to cause mutual interference, whereas logit accumulation can preserve each branch's representation geometry. To check for a small-sample artifact, we repeat the analysis on OpenBMI ($N=54$). Despite greater feature compatibility than on BCIC-IV-2a ($\mathrm{CKA}=0.445$, $\mathrm{Proc}=0.946$), logit fusion improves on feature fusion by about $4.39$ percentage points on average, and the gain remains significantly positively correlated with disagreement ($r=0.341$, $p=0.012$; Figure~\ref{fig:branch_disagreement_gain}). Across both cohorts, greater branch-prediction disagreement was associated with larger accuracy gains from logit-level fusion over feature-level fusion.

\subsection{Trial-Level Reliability and Neurophysiological Cues Support Branch Evidence Use}

\begin{figure}[t]
\centering
\includegraphics[width=\columnwidth]{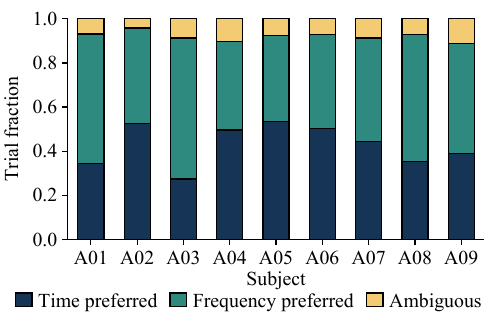}
\caption{Subject-wise trial-level time- or frequency-dominant branch preference on BCIC-IV-2a. Some subjects are time-dominant and others frequency-dominant, yet preference still switches across trials.}
\label{fig:branch_preference}
\end{figure}

Logit fusion sets the fusion space, while trial-level evidence use requires reliability estimates. BCIC-IV-2a shows stable subject-wise preferences (Figure~\ref{fig:branch_preference}): A01, A03, A08, and A09 tend to favor the frequency branch, and A02, A04, and A05 the time branch. Preference still switches across trials within subjects, so reliability is trial-dependent, motivating gated over uniform mutual learning. Gated learning reaches $89.97\pm7.98\%$, slightly above ASLF ($89.78\pm8.01\%$), while ungated learning reaches $89.47\pm7.89\%$. Ungated MNL would trigger guidance on about 92\% of test trials, including trials both branches misclassified. Requiring a reliable teacher reduced this to about 24\%, consistent with the modest gain of 0.19 percentage points over ASLF.

Beyond accuracy, we further examine whether the learned cues are consistent with MI neurophysiology on BCIC-IV-2a. Spatially, input-gradient saliency~\cite{simonyan2014saliency} concentrates on contralateral centro-parietal regions for hand imagery and near the vertex for foot imagery, with weaker diffuse responses for tongue imagery. Temporally, high-saliency responses appear in sustained trial segments rather than uniformly over the entire window. Spectrally, the learnable Morlet sub-band centers cover MI-related low-frequency, $\mu$, and $\beta$ ranges~\cite{pfurtscheller1999erd} and vary across subjects.

\section{Conclusion}

From the perspective of latent neural manifold recovery, this work formulates MI-EEG decoding as three connected modeling steps: coupled in-branch spatial modeling along time-dominant and frequency-dominant TSS paths, ASLF for class-space fusion of heterogeneous evidence, and reliability-gated branch mutual learning with thresholded MNL. This design preserves complementary branch evidence without forcing hidden-space alignment and uses branch guidance only when trial-level predictions are reliable. Within-subject experiments on BCIC-IV-2a, BCIC-IV-2b, HGD, and OpenBMI show consistent state-of-the-art performance. Ablations, diagnostics, and interpretability results further indicate that the gains come from the proposed modeling constraints and remain consistent with MI neurophysiology.

Future work will further broaden the scope of EEG decoding. Dual-view TSS coupling may serve as a feature extraction component for large-scale EEG foundation models, strengthening their ability to capture coupled temporal, spectral, and spatial evidence. The framework can also be extended to broader BCI and disease-related diagnostic tasks, such as neurorehabilitation, motor disorder recognition, and cognitive state assessment.

\section{Disclosure}

The authors used generative AI tools to assist with code debugging and language editing, and independently verified all code, experimental results, analyses, figures, and references, and take full responsibility for the submitted work.

\newpage
\section*{Acknowledgments}

This work was supported by the National Natural Science Foundation of China (Grant No. 62403140), the Hunan Furong Plan for Young Talents (Grant No. 2026RC3015), and the Frontier Interdisciplinary Direction Brain-Computer Interface Project of Central South University.

\bibliography{aaai2027}

\onecolumn
\raggedbottom
\appendix
\setcounter{secnumdepth}{2}
\counterwithin{table}{section}
\counterwithin{figure}{section}
\newcommand{\appendixsection}[1]{%
  \refstepcounter{section}%
  \section*{Appendix~\thesection.\enspace #1}%
}

\appendixsection{Last-Epoch Results and Seed Stability}
\label{app:stability}

\subsection{Last-Epoch Accuracy and Training Curves}
To supplement the best epoch accuracies in the main paper, we report last epoch accuracy and subject-wise test accuracy trajectories across epochs for all four datasets. Because MI-EEG datasets usually contain limited trials, introducing separate validation and test sets would further reduce the trials available for training or evaluation. We therefore follow the established within-subject cross-session protocol and record best epoch and last epoch test accuracy on the test session. Table~\ref{tab:supp_last_epoch} lists subject-wise last-epoch results for BCIC-IV-2a, BCIC-IV-2b, and HGD. Figures~\ref{fig:supp_2a_subject_curves}--\ref{fig:supp_openbmi_heatmap} show subject-wise epoch accuracy for all four datasets: line plots are used for BCIC-IV-2a, BCIC-IV-2b, and HGD, while a heatmap is used for OpenBMI to avoid excessive curve overlap across 54 subjects.

\begin{center}
\begin{minipage}[c]{\linewidth}
\centering
\small
\setlength{\tabcolsep}{1.2pt}
\begin{tabular*}{\textwidth}{@{\extracolsep{\fill}}l*{15}{c}@{}}
\toprule
Dataset & 01 & 02 & 03 & 04 & 05 & 06 & 07 & 08 & 09 & 10 & 11 & 12 & 13 & 14 & Avg. $\pm$ Std. \\
\midrule
BCIC-IV-2a & 93.40 & 60.76 & 96.18 & 90.97 & 82.29 & 73.96 & 96.88 & 88.19 & 87.15 & -- & -- & -- & -- & -- & \textbf{85.53 $\pm$ 11.73} \\
BCIC-IV-2b & 75.31 & 66.43 & 79.69 & 96.88 & 97.50 & 87.19 & 87.19 & 91.88 & 85.00 & -- & -- & -- & -- & -- & \textbf{85.23 $\pm$ 10.13} \\
HGD & 88.12 & 89.38 & 100.00 & 100.00 & 100.00 & 96.25 & 96.23 & 98.75 & 99.38 & 95.62 & 98.12 & 95.62 & 97.48 & 81.88 & \textbf{95.49 $\pm$ 5.38} \\
\bottomrule
\end{tabular*}
\captionof{table}{Subject-wise last-epoch accuracy (\%). The subject prefixes are A for BCIC-IV-2a, B for BCIC-IV-2b, and S for HGD. Dashes indicate that a subject index does not apply to that dataset.}
\label{tab:supp_last_epoch}
\end{minipage}
\end{center}

\begin{center}
\begin{minipage}[c]{\linewidth}
\centering
\includegraphics[width=0.83\linewidth]{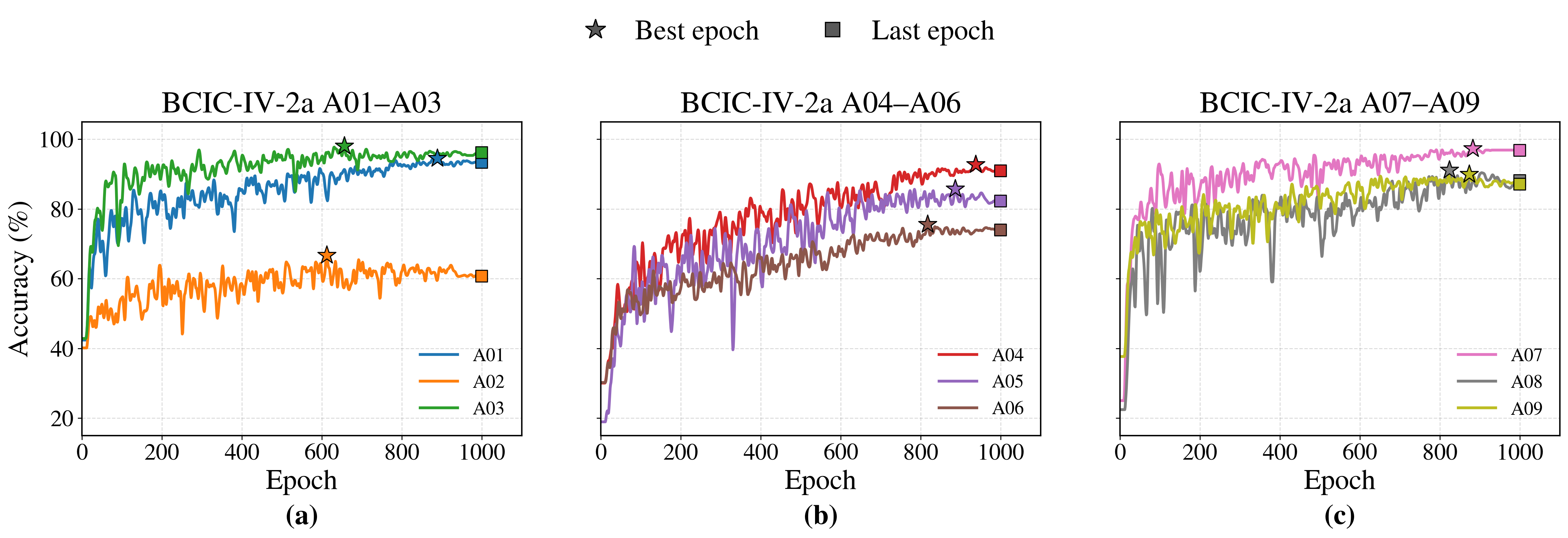}
\captionof{figure}{Subject-wise epoch accuracy curves on BCIC-IV-2a. Stars mark best epochs, and squares mark last epochs.}
\label{fig:supp_2a_subject_curves}
\end{minipage}
\end{center}

\begin{center}
\begin{minipage}[c]{\linewidth}
\centering
\includegraphics[width=0.83\linewidth]{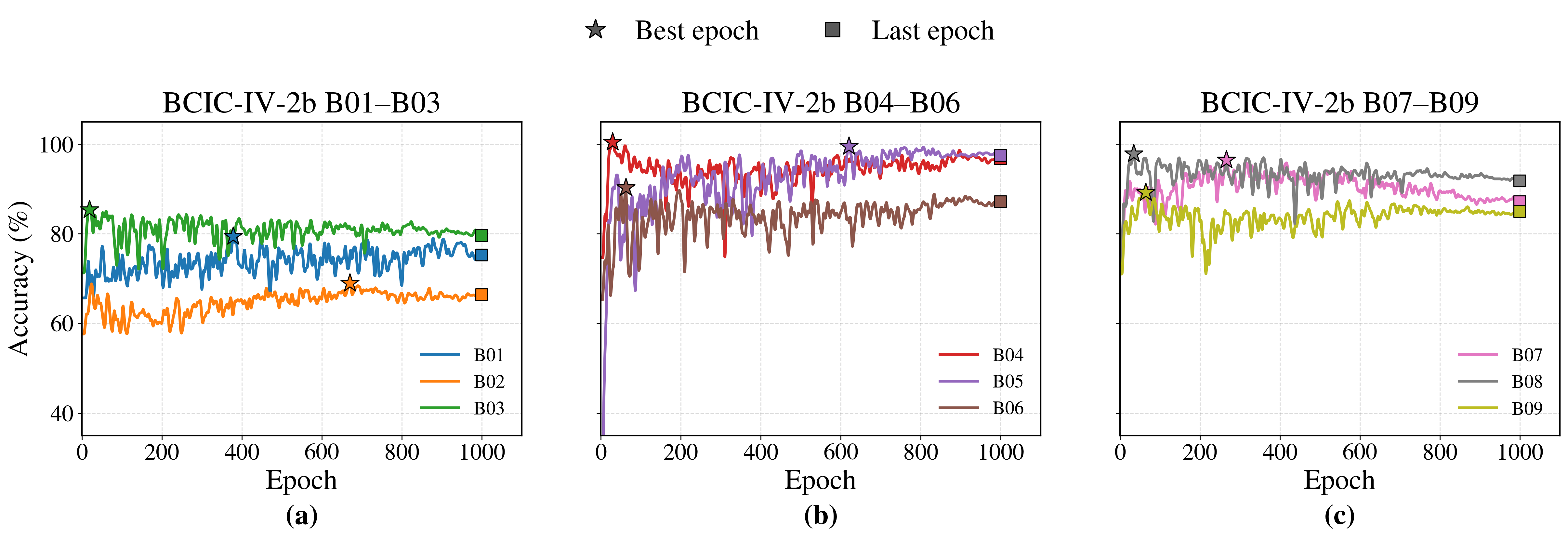}
\captionof{figure}{Subject-wise epoch accuracy curves on BCIC-IV-2b. Stars mark best epochs, and squares mark last epochs.}
\label{fig:supp_2b_subject_curves}
\end{minipage}
\end{center}

Last epoch accuracy reaches 85.53 $\pm$ 11.73\% on BCIC-IV-2a, 85.23 $\pm$ 10.13\% on BCIC-IV-2b, 95.49 $\pm$ 5.38\% on HGD, and 74.41 $\pm$ 14.72\% on OpenBMI. On BCIC-IV-2a, most subjects improve rapidly at early epochs and then continue to increase gradually or remain stable, indicating that performance does not rely only on transient peak epochs. BCIC-IV-2b also converges quickly, but its three-channel setting provides limited spatial evidence, and several subjects show late-stage fluctuation or plateauing, suggesting mild overfitting and explaining its relatively weaker last epoch behavior. HGD subjects generally reach high accuracy early and remain stable in later training, consistent with its strongest last epoch result. The OpenBMI heatmap shows clear inter-subject variability, but most subjects still exhibit a transition from lower to higher accuracy as training proceeds, and the last epoch retains a good overall accuracy level. Overall, the subject-wise training trajectories across the four datasets support stable training behavior under different dataset scales and channel settings.

\clearpage
\begin{center}
\begin{minipage}[t]{0.485\linewidth}
\centering
\includegraphics[width=0.89\linewidth]{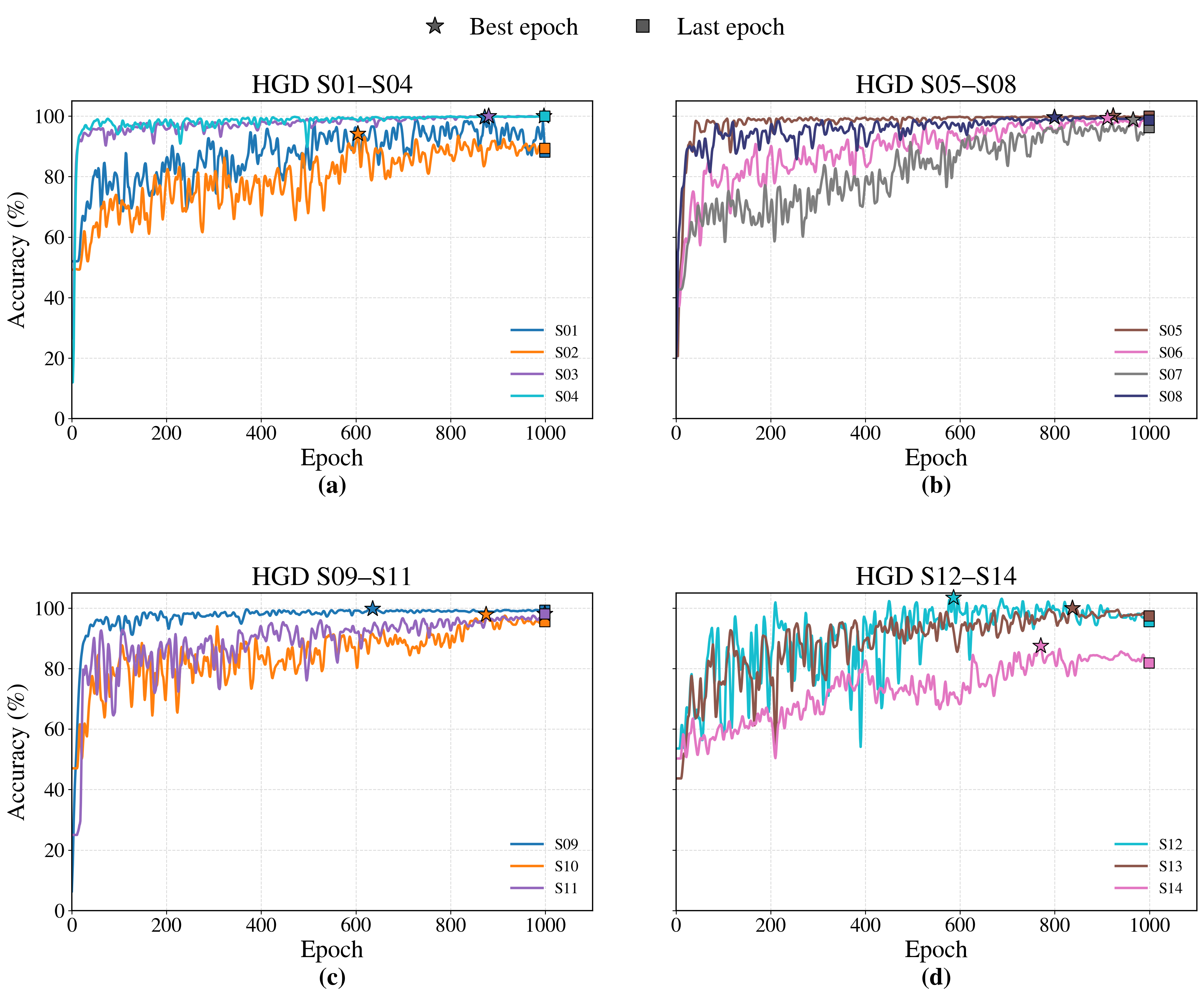}
\captionof{figure}{Subject-wise epoch accuracy curves on HGD. Stars mark best epochs, and squares mark last epochs.}
\label{fig:supp_hgd_subject_curves}
\end{minipage}
\hfill
\begin{minipage}[t]{0.485\linewidth}
\centering
\includegraphics[width=0.89\linewidth]{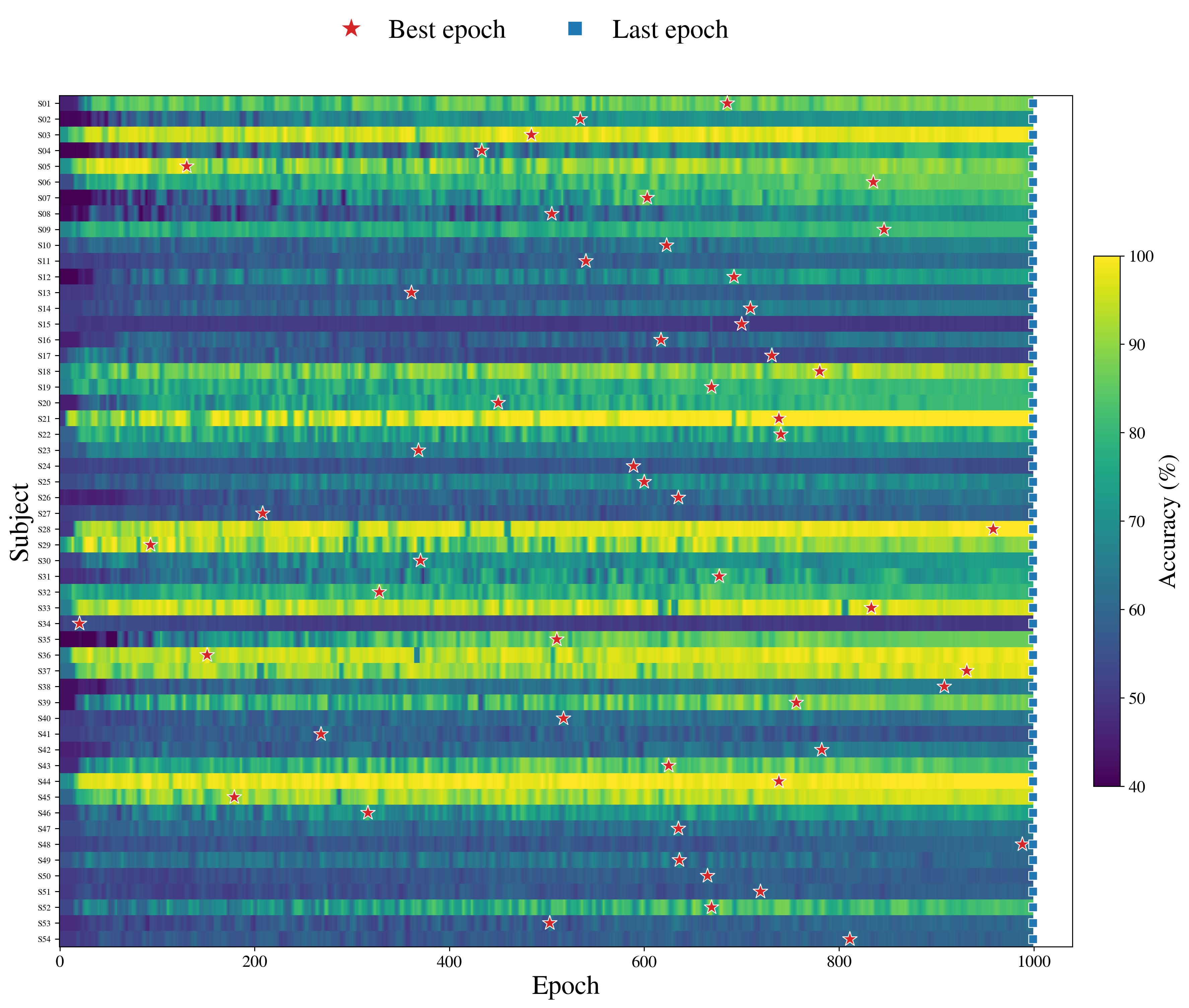}
\captionof{figure}{Subject-wise epoch accuracy heatmap on OpenBMI. Stars mark best epochs, and squares mark last epochs.}
\label{fig:supp_openbmi_heatmap}
\end{minipage}
\end{center}

\subsection{Stability Across Random Seeds}
We repeated the experiments with five additional random seeds (60264, 42156, 44649, 46927, and 97870) using the same within-subject splits and training settings as in the main paper. For each subject, best-epoch accuracy is the highest test accuracy across 1,000 epochs, and last-epoch accuracy is the test accuracy at epoch 1,000. Table~\ref{tab:supp_seeds} reports means and standard deviations across seeds. Standard deviations ranged from 0.16\% to 0.58\%, indicating stable results across the tested seeds.

\begin{center}
\begin{minipage}[c]{\linewidth}
\centering
\small
\begin{tabular}{@{}lcc@{}}
\toprule
Dataset & Best Epoch (\%) & Last Epoch (\%) \\
\midrule
BCIC-IV-2a & $89.54\pm0.30$ & $86.12\pm0.53$ \\
BCIC-IV-2b & $90.20\pm0.20$ & $85.94\pm0.58$ \\
HGD & $98.02\pm0.24$ & $95.76\pm0.47$ \\
OpenBMI & $81.46\pm0.16$ & $75.44\pm0.32$ \\
\bottomrule
\end{tabular}
\captionof{table}{Best- and last-epoch test accuracy across five additional random seeds.}
\label{tab:supp_seeds}
\end{minipage}
\end{center}

\appendixsection{Cross-Architecture Validation with TSFCNet}
\label{app:tsfcnet}

We evaluated TSFCNet~\cite{zhi2023multidomain} on BCIC-IV-2a using the same within-subject cross-session protocol as in the main paper. We kept its three-branch backbone fixed and varied the fusion module. TSFCNet first splits the input into nine fixed 4-Hz bands spanning 4--40~Hz. The channel branch uses an all-electrode convolution for spatial mixing and computes variance over ten temporal windows. The filter-bank branch swaps the electrode and frequency-band axes, mixes all bands with a convolution, and computes windowed variance. The 2D convolution branch applies a local $2\times16$ kernel followed by variance pooling. Before projection, linear CKA was $0.900\pm0.083$ between the channel and filter-bank branches and $0.528\pm0.215$ and $0.472\pm0.179$ between the 2D branch and those two branches, respectively. In Table~\ref{tab:supp_tsfcnet}, logit addition scored highest (81.87\%), 5.91 percentage points above feature addition. Logit concatenation improved on feature concatenation by 2.24 percentage points. These comparisons reproduce the main-paper trend on a separate backbone.

{\centering
\begin{minipage}{\linewidth}
\centering
\small
\begin{tabular}{@{}llc@{}}
\toprule
Fusion Level & Method & Accuracy (\%) \\
\midrule
Feature-level & Add & $75.96\pm13.58$ \\
 & Concat & $75.85\pm14.44$ \\
 & Weighted & $74.73\pm14.81$ \\
 & Gated & $61.00\pm13.84$ \\
Attention-level & Cross-attention & $63.97\pm14.40$ \\
Logit-level & Concat & $78.09\pm13.30$ \\
 & Weighted & $79.13\pm13.60$ \\
 & Add & \textbf{$81.87\pm11.97$} \\
 & ASLF & $81.21\pm11.96$ \\
\bottomrule
\end{tabular}
\captionof{table}{Fusion-level comparison on BCIC-IV-2a with the TSFCNet backbone held fixed.}
\label{tab:supp_tsfcnet}
\end{minipage}
\par}
\appendixsection{Neurophysiological Interpretability}
\label{app:interpretability}

We further analyze whether the model uses neurophysiologically meaningful temporal, spectral, and spatial cues through input-gradient saliency and learnable wavelet parameters on BCIC-IV-2a.

\noindent
\begin{minipage}[t]{0.32\linewidth}
\centering
\captionsetup{justification=raggedright,singlelinecheck=false}
\parbox[c][1.86in][c]{\linewidth}{\centering
\includegraphics[width=\linewidth,height=1.86in,keepaspectratio]{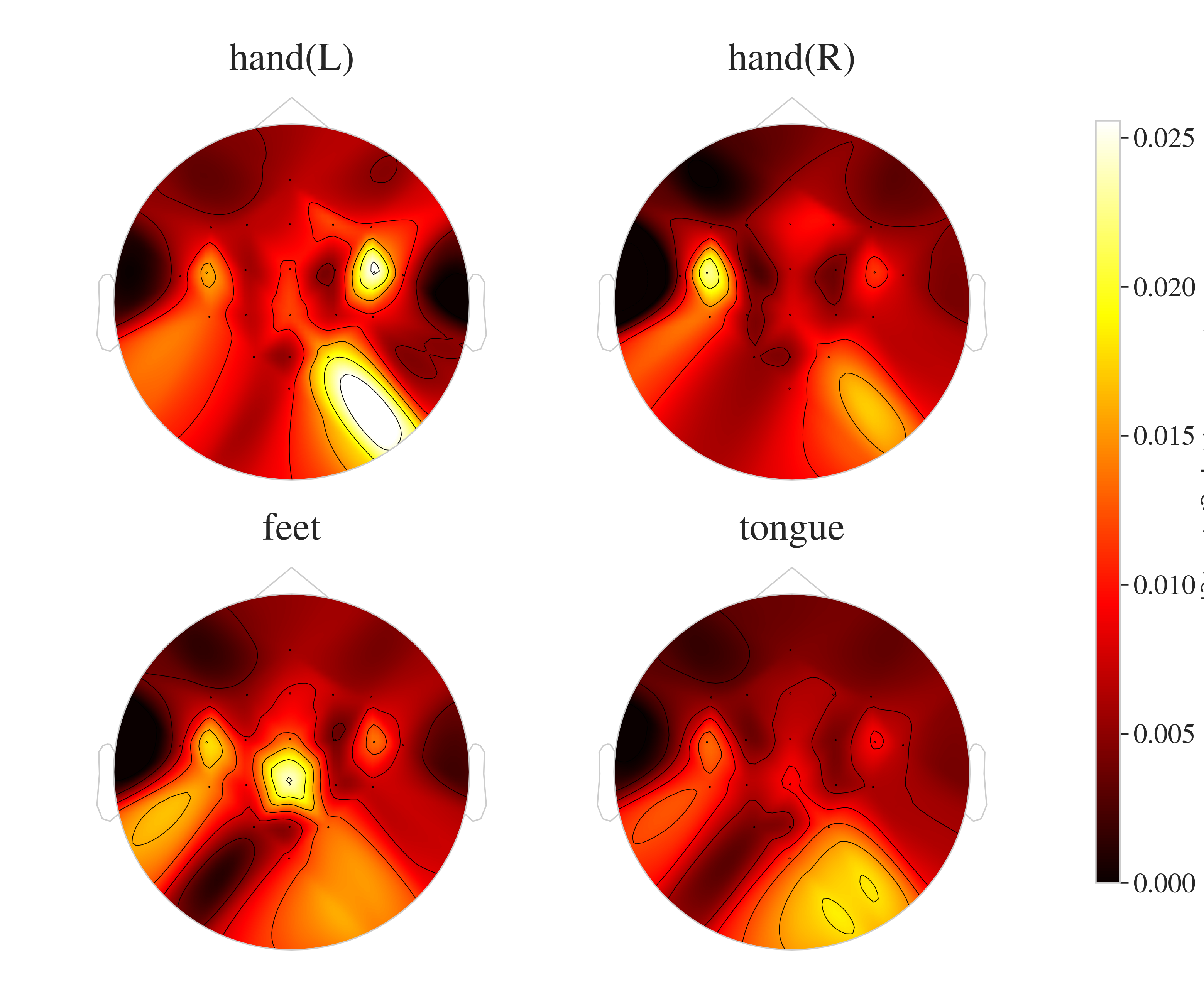}\par}
\captionof{figure}{Scalp topographies obtained by time-averaging input-gradient saliency on subject S3. Top row: left- and right-hand imagery; bottom row: foot and tongue imagery.}
\label{fig:supp_interp_topomap}
\end{minipage}
\hfill
\begin{minipage}[t]{0.32\linewidth}
\centering
\captionsetup{justification=raggedright,singlelinecheck=false}
\parbox[c][1.86in][c]{\linewidth}{\centering
\includegraphics[width=\linewidth,height=1.86in,keepaspectratio]{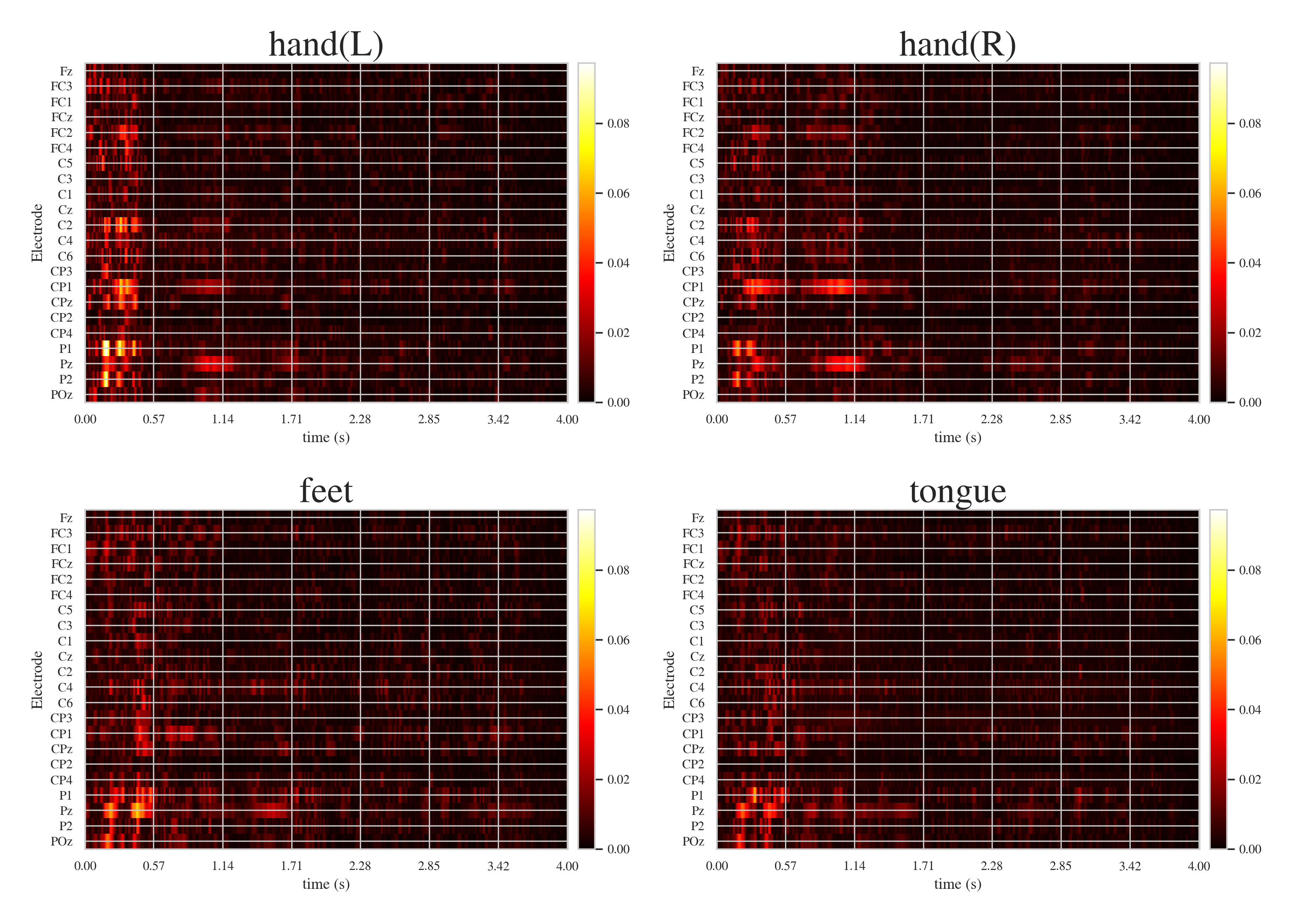}\par}
\captionof{figure}{Class-averaged input-gradient saliency of the time-only branch on subject S1. The four panels correspond to left-hand, right-hand, foot, and tongue imagery.}
\label{fig:supp_interp_time}
\end{minipage}
\hfill
\begin{minipage}[t]{0.32\linewidth}
\centering
\captionsetup{justification=raggedright,singlelinecheck=false}
\parbox[c][1.86in][c]{\linewidth}{\centering
\includegraphics[width=\linewidth,height=1.86in,keepaspectratio]{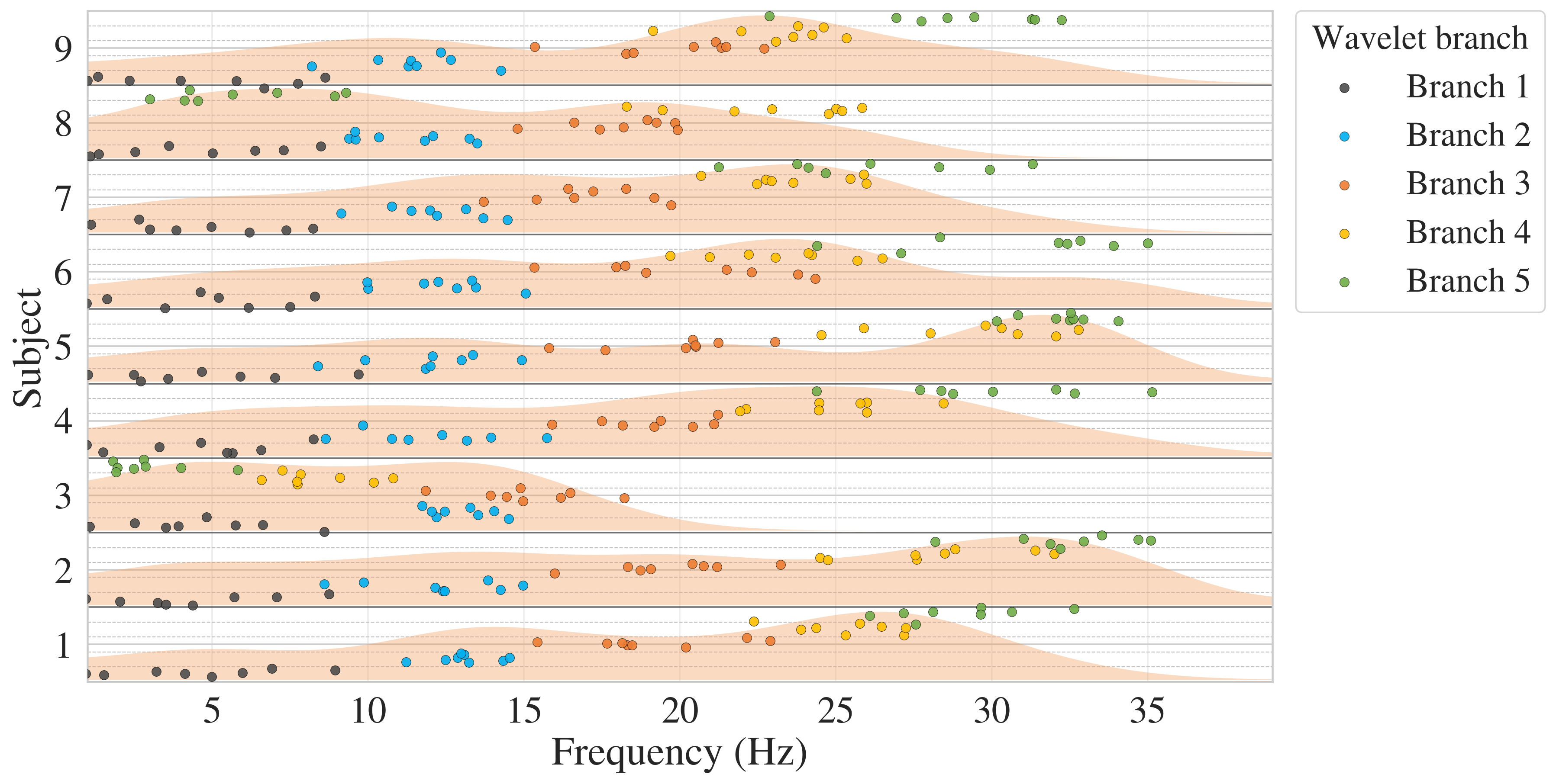}\par}
\captionof{figure}{Center frequencies of the five learnable Morlet wavelet sub-bands ($f_b \approx 100 \cdot a_b$~Hz) across nine subjects.}
\label{fig:supp_interp_wavelet}
\end{minipage}

\subsection{Scalp Topographies Reflect Motor Imagery Neurophysiology}

Figure~\ref{fig:supp_interp_topomap} shows scalp topographies obtained by time-averaging input-gradient saliency. The four classes exhibit distinct spatial patterns consistent with known MI neurophysiology. Left-hand imagery shows stronger responses over right central-parietal regions, whereas right-hand imagery emphasizes left central regions, matching contralateral sensorimotor organization. Foot imagery concentrates near midline central-parietal areas around Cz/CPz, consistent with lower-limb motor representation. Tongue imagery is more diffuse, with weaker localized peaks, suggesting a less focal spatial pattern. Overall, the model's spatial evidence is organized around task-relevant motor areas rather than nonspecific global activity.

\subsection{Temporal Selectivity of the Time Branch}

Figure~\ref{fig:supp_interp_time} reports class-averaged saliency for the time-only branch on subject S1. Compared with the full model, the time branch uses more localized temporal windows, with salient responses in the early imagery period and the middle of the trial. This suggests that the time branch captures transient waveform dynamics, while the frequency branch provides complementary rhythmic-spatial evidence.

\subsection{Sub-Band Adaptation of the Frequency Branch}

Figure~\ref{fig:supp_interp_wavelet} summarizes the center frequencies of five learnable Morlet wavelet sub-bands in the frequency branch ($f_b \approx 100 \cdot a_b$~Hz) across nine subjects. The learned sub-bands cover low-frequency, $\mu$, $\beta$, and adjacent high-$\beta$ ranges, with subject-specific density peaks and no collapse to a single frequency. This indicates adaptive tuning of MI-relevant spectral windows and cross-band complementarity.

\end{document}